\documentclass[11pt,letterpaper]{article}
\usepackage[margin=1in,headheight=14pt,headsep=18pt,footskip=30pt]{geometry}
\usepackage{amsmath}
\usepackage[T1]{fontenc}
\usepackage[utf8]{inputenc}
\usepackage{mathptmx}
\usepackage{tgtermes}

\usepackage{CJKutf8}
\newcommand{\cjk}[1]{\mbox{\begin{CJK}{UTF8}{gbsn}#1\end{CJK}}}
\usepackage[expansion=false]{microtype}
\usepackage{booktabs}
\usepackage{float}
\usepackage{graphicx}
\usepackage[table]{xcolor}
\usepackage[font=small,labelfont=bf,skip=6pt]{caption}
\usepackage[numbers,sort&compress]{natbib}
\usepackage{enumitem}
\usepackage{algorithm}
\usepackage[noend]{algpseudocode}
\usepackage{titlesec}
\usepackage{xurl}
\definecolor{linkblue}{HTML}{1C5CAB}
\usepackage[colorlinks=true,linkcolor=linkblue,citecolor=linkblue,urlcolor=linkblue]{hyperref}
\usepackage[capitalise,noabbrev,nameinlink]{cleveref}
\hypersetup{pdftitle={Let the Reranker Read the Judgment: Long Query-Focused Evidence and a Query-Adaptive Mixture
  of Experts for Legal Retrieval}, pdfauthor={Surya Saka}, pdfkeywords={machine learning, legal information retrieval, reranking, long documents, mixture of experts,
  learning to rank}}
\graphicspath{{figures/}}

\titleformat{\section}{\large\bfseries}{\thesection}{0.6em}{}
\titleformat{\subsection}{\normalsize\bfseries}{\thesubsection}{0.6em}{}
\titlespacing*{\section}{0pt}{14pt plus 4pt minus 2pt}{6pt plus 2pt}
\titlespacing*{\subsection}{0pt}{10pt plus 3pt minus 2pt}{4pt plus 2pt}
\titlespacing*{\paragraph}{0pt}{6pt plus 2pt minus 1pt}{0.8em}
\setlist{itemsep=2pt,topsep=4pt,parsep=0pt}
\algrenewcommand\algorithmicrequire{\textbf{Input:}}
\crefname{algorithm}{Algorithm}{Algorithms}

\newcommand{\ndcg}{nDCG@10}
\newcommand{\pholm}{p_{\text{Holm}}}

\usepackage{fancyhdr}
\fancypagestyle{firstpage}{\fancyhf{}\fancyfoot[C]{\thepage}}
\makeatletter
\renewcommand{\@maketitle}{
  \null\vskip 0.1in
  \hrule height 1pt\relax
  \vskip 0.22in
  {\centering\Large\scshape Let the Reranker Read the Judgment:\\[3pt]
   Long Query-Focused Evidence and a Query-Adaptive\\[3pt] Mixture of Experts for Legal Retrieval\par}
  \vskip 0.2in
  \hrule height 1pt\relax
  \vskip 0.3in
  {\centering{\bfseries Surya Saka}\,\textsuperscript{$*$1}\par\vskip 3pt
   \textsuperscript{1}JudicialMind\par}
  \vskip 0.25in}
\makeatother
\renewenvironment{abstract}{
  \begin{center}\bfseries\scshape Abstract\end{center}\vspace{-2pt}
  \begin{list}{}{\setlength{\leftmargin}{0.45in}\setlength{\rightmargin}{0.45in}\setlength{\topsep}{0pt}}
  \item\relax\small}{\end{list}}
\newcommand{\keywords}[1]{\vskip 8pt\noindent\textit{Keywords}\enspace #1\par\vskip 4pt}

\begin{document}
\maketitle
\thispagestyle{firstpage}
\begingroup\renewcommand{\thefootnote}{$*$}\footnotetext{\texttt{Surya@judicialmind.ai}}\endgroup

\begin{abstract}
\noindent Legal retrieval systems rerank the candidates of a dense retriever with a cross-encoder, but they usually show
the reranker only the opening of each document or a single matching passage. Legal documents are long, and the text that
decides relevance, such as the court's reasoning on the point at issue or a clause deep inside a licence, often lies far
from the opening. Current rerankers read up to 32K tokens per query--document pair, so the evidence they see can be
selected instead of truncated. We propose \emph{long query-focused evidence}: for every candidate, an excerpt of up to
16,000 characters that keeps the document's opening, the passages most similar to the query in their original order,
and the operative part of judgments. With an off-the-shelf reranker and no training, it raises macro \ndcg{} on 21 legal
retrieval datasets in four languages from 79.40 to 81.30 and on judgments of the European Court of Human Rights from
55.8 to 70.9. The gain carries over to a second reranker, and of the three parts of the excerpt the query-matched passages matter most. A query-adaptive fuser, a two-expert mixture of experts gated by query-performance signals and trained across datasets,
raises the 21-dataset average to 81.60.
Evaluated leave-one-dataset-out, the system scores 89.26 \ndcg{} on the ten original datasets of the Massive Legal
Embedding Benchmark (MLEB) and 87.18 on all twelve, against 86.38 and 81.86 for the best published single embedding
models. Frozen and run once on three new datasets, its linear and mixture-of-experts variants improve over reranking with
short evidence (the opening and the best passage) by 2.42 and 2.57 points (Holm-corrected $p=0.0002$). The median query takes 0.30--0.49\,s.
\end{abstract}

\begin{figure}[t]
  \centering
  \includegraphics{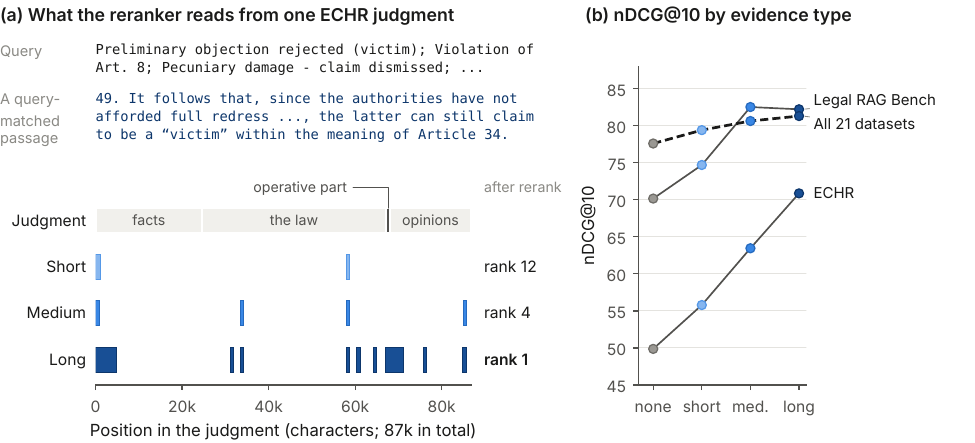}
  \caption{\textbf{What the reranker reads decides where a long judgment lands.} (a)~An ECHR query and its relevant
  judgment (87k characters; two separate opinions follow the operative part). Bars mark the text each evidence type
  sends to the reranker. The first stage ranks the judgment first. Short evidence (the opening and the best passage)
  demotes it to rank~12 and medium evidence (800 characters from each end and two passages) to rank~4. Long
  query-focused evidence, made of the opening, query-matched passages from across the judgment and the operative part,
  restores rank~1. (b)~\ndcg{} of the same first stage reranked with each evidence type; no training is involved.}
  \label{fig:teaser}
\end{figure}

\section{Introduction}
\label{sec:intro}
Legal research tools and retrieval-augmented legal assistants depend on retrieval: if the governing provision,
holding or clause is not retrieved, a downstream language model cannot recover it \citep{lewis2020rag}. The
standard design retrieves candidates with dense embeddings \citep{karpukhin2020dpr} and reorders them with a
cross-encoder that reads the query and each candidate together \citep{nogueira2019passage,lin2021pretrained}.

Current practice shows the reranker only a small part of each candidate. A candidate is commonly represented by its
first few hundred tokens or by its best-matching passage \citep{dai2019deeper}, a convention that suits passage-ranking
benchmarks with short documents, although current rerankers accept 32K tokens per query--document pair
\citep{voyage2026rerank3}. Legal documents are long. In the collections we study, the median ECHR judgment has 29.8k
characters, a Singapore judgment 29.4k, a German court decision 15.5k and an Irish statute 12.7k. The text that decides
relevance is often far from the opening, in the court's reasoning on the point in question, in the operative part of a
judgment or in a clause in the middle of a licence, and a reranker that does not see this text cannot judge relevance by
it. \Cref{fig:teaser}a shows one such case. The first stage ranks the relevant ECHR judgment first, and a reranker that
reads its opening and one passage demotes it to rank~12.

The long window of current rerankers turns evidence construction into a selection problem. \emph{Long query-focused
evidence} (\cref{sec:evidence}) fills a 16,000-character budget with the document's opening, the passages most similar
to the query, kept in their original order, and the operative part of a judgment, located with markers for several
legal traditions. The passage similarities come from the first stage, so the excerpt needs no training, no legal
annotation and no extra model call. The first stage already locates query-relevant text anywhere in a long document, so the reranker can judge these
passages together and in context. Reading this excerpt, the same reranker ranks the judgment in \cref{fig:teaser}a first
again.

A reranker that reads more is stronger on average but not uniformly reliable. On bar-exam questions, long fact patterns
matched against short rules, reranking with long evidence scores 64.0 \ndcg{} against 67.7 for the first stage. We
therefore learn, per query, how far to trust the reranker: a mixture of two linear experts \citep{jacobs1991adaptive}
whose gate reads query-performance-prediction (QPP) signals \citep{cronen2002predicting,shtok2012predicting}, trained
with a listwise loss \citep{cao2007listnet} on datasets other than the one it is evaluated on.

We evaluate on 21 legal retrieval datasets in English, German, Chinese and French, including the twelve datasets of the
Massive Legal Embedding Benchmark \citep[MLEB;][]{mleb2025}. Every learned component is scored on a dataset excluded from
its training, and two configurations were frozen by a rule written in advance and evaluated once on three new datasets,
one of them Vietnamese. Our contributions are:
\begin{itemize}
  \item \textbf{Long query-focused evidence}, a training-free excerpt that lets an off-the-shelf reranker use its long
  window on long legal documents. It raises macro \ndcg{} over the 21 datasets from 79.40 to 81.30 ($p=0.0002$) and
  on ECHR by 15.1 points, with similar gains for a second reranker (\cref{sec:rq1}). Ablations show that the query-matched passages matter most, that 16k characters suffice, and that the opening,
  the operative-part locator and the passage order make no measurable difference on average (\cref{sec:rq2}).
  \item \textbf{A query-adaptive fuser}, a QPP-gated mixture of experts trained across datasets, which raises the 21-dataset average to
  81.60 and learns to discount the reranker for long fact-pattern queries (\cref{sec:rq3,sec:gate}). With it the system
  reaches 89.26 \ndcg{} on the ten original MLEB datasets and 87.18 on all twelve, against 86.38 and 81.86 for the best
  published single embedding models (\cref{sec:rq4}).
  \item \textbf{A cross-dataset protocol with a one-shot test}. Every learned part is evaluated leave-one-dataset-out, and the final
  systems were frozen by a declared rule before a one-shot test on three new datasets, where they improve over
  short-evidence reranking by 2.42 and 2.57 points (Holm-corrected $p=0.0002$) and answer a query in 0.30--0.49\,s at
  the median (\cref{sec:rq5,sec:rq6}).
\end{itemize}

\begin{figure}[t]
  \centering
  \includegraphics{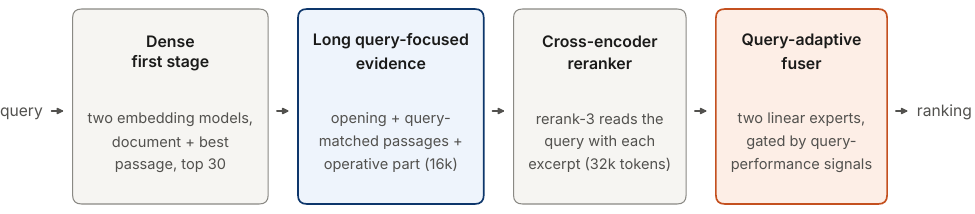}
  \caption{\textbf{System overview.} A two-model dense first stage selects 30 candidates. Each candidate is turned into
  a long query-focused excerpt, a cross-encoder scores the 30 query--excerpt pairs in one call, and a query-adaptive
  fuser combines first-stage and reranker signals. Only the fuser is trained. Highlighted: our two components.}
  \label{fig:pipeline}
\end{figure}

\section{Related Work}
\label{sec:related}
\paragraph{Legal information retrieval.} Shared tasks and datasets cover case and statute retrieval in many
jurisdictions: COLIEE \citep{rabelo2022coliee}, AILA \citep{bhattacharya2019aila}, LeCaRD and LeCaRDv2
\citep{ma2021lecard,li2024lecardv2}, GerDaLIR \citep{wrzalik2021gerdalir} and BSARD \citep{louis2022statutory}. MTEB
contains a legal retrieval suite \citep{muennighoff2023mteb}, partly derived from LegalBench \citep{guha2023legalbench}.
LegalBench-RAG \citep{pipitone2024legalbenchrag} targets retrieval for generation, and Bar Exam QA and Housing Statute QA
\citep{zheng2025reasoning} target retrieval that requires legal reasoning. MLEB \citep{mleb2025} collects ten datasets
over several jurisdictions and document types and was extended with ECHR and Legal RAG Bench
\citep{butler2026legalragbench}. \Citet{feng2024legal} survey legal case retrieval. Several models exploit the structure
of legal documents. BERT-PLI scores paragraph-level interactions between cases \citep{shao2020bertpli}, Lawformer
pre-trains a long-document encoder on Chinese legal text \citep{xiao2021lawformer}, and SAILER pre-trains with the fact,
reasoning and decision sections of judgments \citep{li2023sailer}. These models need legal training data or legal
pre-training in the target language. We leave general embedding and reranking models unchanged and decide what text
they see, which applies across the jurisdictions and four languages of our data.

\paragraph{Long documents in neural ranking.} Rerankers with a short input window score a long document through its
passages, by its first passage, its best passage or a sum over passages \citep{dai2019deeper}, by learned aggregation of
passage representations \citep{li2023parade}, or with a cheap model that selects the passages a costly model reads \citep{hofstatter2021idcm}. KeyB joins the best pre-ranked blocks of a long
document into a short input for BERT \citep{li2023keyb}, and EviRerank builds a compact evidence context under a token
cap for LLM rerankers \citep{li2024evirerank}.
Long-context encoders such as Longformer \citep{beltagy2020longformer} enlarge the window instead. We also select evidence, but for a cross-encoder that
already reads 32K tokens, with passage scores from the first-stage embeddings, and we keep the opening and the
operative part of judgments next to the query-matched passages. Long-context models do not use all positions of their input equally \citep{liu2024lost}, so we bound the
excerpt, keep its passages in document order, and test both choices (\cref{sec:rq2}).

\paragraph{Fusion and learning to rank.} Score-level combination of rankers \citep{fox1994combination} requires score
normalisation \citep{montague2001normalization}, which rank-based fusion avoids \citep{cormack2009rrf}. We normalise
each query's scores with robust $z$-scores \citep{rousseeuw1993alternatives} and learn the combination with a listwise
loss \citep{cao2007listnet,burges2010ranknet}. Multi-stage pipelines usually order candidates by the cross-encoder score
alone \citep{nogueira2019multistage,lin2021pretrained}, and sequence-to-sequence and LLM rerankers
\citep{zhuang2023rankt5,sun2023rankgpt} raise the cost per candidate further. We keep one cross-encoder call per query
and learn when its score should be trusted.

\paragraph{Query performance prediction and mixtures of experts.} QPP estimates retrieval quality without relevance
labels, for example from the clarity of the retrieved set \citep{cronen2002predicting} or the dispersion of retrieval
scores \citep{shtok2012predicting}; \citet{carmel2010estimating} give an overview. A mixture of experts routes each input
to specialised sub-models through a learned gate \citep{jacobs1991adaptive,shazeer2017outrageously}. We use QPP signals
as the gate's inputs, so that the weight on the reranker can depend on the query. Generalisation to unseen collections is central to zero-shot retrieval evaluation \citep{thakur2021beir}. We train every learned part
leave-one-dataset-out and test the frozen system once on new datasets.

\section{Method}
\label{sec:method}
Given a query $q$ and a corpus $\mathcal D$, the system (\cref{fig:pipeline}) retrieves $K=30$ candidates with a
calibrated dense first stage (\cref{sec:firststage}), builds an evidence excerpt for every candidate
(\cref{sec:evidence}), scores the 30 query--excerpt pairs with a cross-encoder reranker in one request, and combines
first-stage and reranker signals with a learned fuser that adapts to the query (\cref{sec:fusion}). The final ranking
re-orders the 30 candidates, which stay above all other documents.

\subsection{Calibrated dense first stage}
\label{sec:firststage}
Each document $d$ is split into passages $c$ of at most 256 tokens by packing paragraphs, then lines, then sentences, so
that passages end at natural boundaries. For an embedding model $m$ we compute the similarity of $q$ to the whole
document and to its best passage,
\begin{equation}
  s^{\text{doc}}_m(q,d)=\cos(\mathbf e_q,\mathbf e_d),\qquad
  s^{\text{psg}}_m(q,d)=\max_{c\in d}\,\cos(\mathbf e_q,\mathbf e_c).
\end{equation}
The two views fail in different ways. A whole-document vector dilutes a single relevant provision in a long judgment,
and the best passage misses relevance spread over a document. Their raw scores are not comparable across views, models
and queries, so we standardise each over the corpus with a robust $z$-score \citep{rousseeuw1993alternatives},
\begin{equation}
  z(x_d)=\frac{x_d-\operatorname{med}_{d'\in\mathcal D}x_{d'}}{\max\big(1.4826\cdot\operatorname{MAD}_{d'\in\mathcal D}\,x_{d'},\;10^{-6}\big)},
\end{equation}
and average them, $f_m(q,d)=\tfrac12 z(s^{\text{doc}}_m)+\tfrac12 z(s^{\text{psg}}_m)$. The first stage averages $f_m$
over two models, voyage-4-large \citep{voyage2026voyage4} and pplx-embed-v1-4b \citep{perplexity2026embed}, and passes the
top $K=30$ documents to the reranker.

\subsection{Long query-focused evidence}
\label{sec:evidence}
The reranker reads up to 32K tokens per pair, but 30 whole judgments make a query expensive, and the passages that
decide relevance can lie anywhere in a long document. We therefore build each excerpt from the passages that the first stage finds most similar to the query, and add
the parts of a document that say what it is and what it decides. For each candidate we construct one excerpt $x(q,d)$
under a character budget $B$ (\cref{alg:evidence}). The budget is 16,000 characters, or 8,000 when the text is mainly
Chinese or Japanese (more than 400 such characters among the first 2,000), where one character carries about one token.
A document that fits the budget is sent whole. Otherwise the excerpt concatenates three parts, separated by an ellipsis
line:
\begin{itemize}
  \item \textbf{Opening} ($0.30B$): the first 4,800 characters, with the title, the parties and the procedural history
  of a judgment or the first provisions of a statute.
  \item \textbf{Query-matched passages} (up to $0.45B$): the document's passages in order of their similarity to the
  query, computed with the voyage-4-large passage embeddings that the first stage already holds. Passages are added until
  the next one would exceed the share. A passage whose first 150 characters already occur in the opening or the closing
  part is skipped. The selected passages are then put back into document order, so that, for example, a holding follows
  its reasoning.
  \item \textbf{Operative part} ($0.25B$): the part of a judgment that states the decision, found by the locator below,
  or the last $0.25B$ characters if no marker is found.
\end{itemize}
The construction reuses stored passage embeddings and costs one matrix--vector product per candidate.

\begin{algorithm}[t]
\caption{Long query-focused evidence for one candidate document}
\label{alg:evidence}
\begin{algorithmic}[1]
\Require query $q$; document $d$ with passages $c_1,\dots,c_n$ in order; $\sigma_i=\cos(\mathbf e_q,\mathbf e_{c_i})$;
budget $B$
\If{$|d|\le B$} \Return $d$ \EndIf
\State $H\gets$ first $0.30B$ characters of $d$ \Comment{opening}
\State $T\gets\textsc{OperativePart}(d,\,0.25B)$; \textbf{if} $T$ is empty \textbf{then} $T\gets$ last $0.25B$
characters of $d$
\State $S\gets\emptyset$; $u\gets 0$
\For{$i$ in order of decreasing $\sigma_i$}
  \If{$u+|c_i|>0.45B$} \textbf{break} \EndIf
  \If{the first 150 characters of $c_i$ occur in $H$ or in $T$} \textbf{continue} \EndIf
  \State $S\gets S\cup\{i\}$; $u\gets u+|c_i|$
\EndFor
\State \Return $H,\ c_{i_1},\dots,c_{i_m},\ T$ joined by ellipsis lines, where $i_1<\dots<i_m$ are the elements of $S$
\end{algorithmic}
\end{algorithm}

\paragraph{Operative-part locator.} Where a judgment states its decision differs between legal traditions. It comes at
the end in common-law, ECHR and Chinese judgments (``FOR THESE REASONS, THE COURT\,\ldots'', \cjk{判决如下}) and at the
start in German judgments (\emph{Tenor}). The locator first looks for a \emph{Tenor} heading within the first 3,000
characters and takes the text up to the next \emph{Gründe}, \emph{Tatbestand} or \emph{Entscheidungsgründe} heading.
Otherwise it searches the text after its first 30\% for an ordered list of end markers (\cref{app:markers}) and takes the
last occurrence of the first marker that matches. It finds a marker in all 200 ECHR judgments, 99.5\% of LeCaRDv2,
72.6\% of AILA case documents, 66.0\% of GerDaLIR and 19.8\% of Singapore judgments, and in almost no statute, contract
or guidance document, where the closing text is used instead.

\paragraph{Reference evidence.} We compare against two shorter constructions. \emph{Short evidence} is the first 1,200
characters followed by the best-matching passage, or the best passage alone when it starts within the first 1,200
characters. It follows the first- and best-passage representations of neural ranking \citep{dai2019deeper}
and fits in a few hundred tokens. \emph{Medium evidence} is the whole document up to 2,400 characters, and otherwise the
first and last 800 characters with the two best passages between them. Medium and long evidence coincide for documents of up to 2,400 characters, and long evidence is the
whole document up to 16,000 characters.

\paragraph{Reranker.} We use rerank-3 \citep{voyage2026rerank3}, a cross-encoder with a 32K-token window per
query--document pair. Each query is sent once with its 30 excerpts, and the query text is passed unchanged.

\subsection{Query-adaptive fusion}
\label{sec:fusion}
The reranker score is the strongest single signal but not a uniformly reliable one. The fuser combines it with
first-stage evidence and lets the combination depend on the query.

\paragraph{Candidate features.} For each candidate we use the whole-document and best-passage $z$-scores of
each embedding model, the $z$-scores of the second-best, the first and the last passage (voyage-4-large), the log
first-stage rank, the log number of passages, and the reranker score as a raw value, as a $z$-score within the 30
candidates and as a log rank. No feature uses relevance labels, and all are standardised on the training set.

\paragraph{Gate inputs.} Nine query-level signals describe how trustworthy each ranking looks: the first stage's
top-1 score and its margin over the second candidate, the reranker's top-1 score and margin, three Spearman correlations
over the 30 candidates (reranker vs.\ first stage, document vs.\ passage view, voyage-4-large vs.\ pplx-embed-v1-4b),
the coherence of the top 10 (mean pairwise cosine) and the log query length. Signals of this kind predict retrieval
quality without labels \citep{cronen2002predicting,shtok2012predicting,carmel2010estimating}.

\paragraph{Mixture of experts (MoE).} With standardised candidate features $\tilde{\mathbf x}_{qd}$ and gate inputs
$\tilde{\mathbf m}_q$, the score is
\begin{equation}
  s(q,d)=\sum_{k=1}^{E} g_k(q)\,\mathbf w_k^{\top}\tilde{\mathbf x}_{qd},\qquad
  \mathbf g(q)=\operatorname{softmax}\big(\mathbf V\tilde{\mathbf m}_q+\mathbf b\big),
\end{equation}
with $E=2$ linear experts. The gate sees only query-level signals, so it decides per query how the first stage and the
reranker are weighed, while the ranking within a query stays linear in the features.

\paragraph{Training.} We minimise the listwise softmax cross-entropy over each query's 30 candidates
\citep{cao2007listnet}, with the graded relevance labels normalised to sum to one as the target distribution, plus
$\lambda(\lVert\mathbf W\rVert^2+\lVert\mathbf V\rVert^2)$ with $\lambda=0.01$, using L-BFGS. Queries without a relevant
candidate among the 30 carry no signal and are skipped. Each training dataset receives the same total weight, so that
large datasets do not dominate.

\paragraph{Linear variant.} The linear fuser scores $s(q,d)=\mathbf w^{\top}\tilde{\mathbf x}_{qd}$ with the candidate
features of five embedding models (voyage-4-large, voyage-4, voyage-4-lite, pplx-embed-v1-4b and pplx-embed-v1-0.6b), the
query length and two corpus-size descriptors, plus the 110 products of ten key features (the main embedding and
reranker scores, passage $z$-scores and first-stage rank) with eleven context variables (document length, query length,
corpus size and the eight QPP signals). The products let the weights vary with the context, as the gate does in the
mixture, without a softmax. It uses the same loss with penalty $\tfrac{\lambda}{2}\lVert\mathbf w\rVert^2$,
$\lambda=0.3$ (L-BFGS-B).

\section{Experimental Setup}
\label{sec:setup}

\paragraph{Datasets.} We use 24 legal retrieval datasets (\cref{tab:datasets} in \cref{app:datasets}). Twenty-one are
used for development and leave-one-dataset-out evaluation:
\begin{itemize}
  \item \textbf{DEV-7}, seven legal datasets from MTEB \citep{muennighoff2023mteb}: AILA case documents and statutes
  \citep{bhattacharya2019aila}, legal summarisation, corporate lobbying \citep{guha2023legalbench}, LegalQuAD (German),
  LeCaRDv2 (Chinese) \citep{li2024lecardv2} and GerDaLIR (German) \citep{wrzalik2021gerdalir};
  \item \textbf{MLEB-10}, the ten datasets of MLEB \citep{mleb2025}, and \textbf{MLEB-12}, which adds the two datasets
  added to MLEB in 2026, Legal RAG Bench \citep{butler2026legalragbench} and ECHR;
  \item BSARD (French statutes) \citep{louis2022statutory} and Open Australian Legal QA \citep[OALQA;][]{butler_oalqa}.
\end{itemize}
Three further datasets were held back and used once (see Protocol below): \textbf{Housing QA}, the MTEB version of
Housing Statute QA \citep{zheng2025reasoning}; \textbf{Legal RAG QA}, questions over the sections of an open US
criminal-law textbook \citep{butler2026legalragqa}; and the \textbf{Zalo} legal text retrieval data in Vietnamese
\citep{zalo2021legal}. The 24 datasets span case law, legislation, regulatory guidance and contracts, from 45 to 2,124
queries and from 65 to 61,425 documents, with median document lengths between 236 and 29,790 characters. We report
\ndcg{} ($\times100$, higher is better), macro-averaged over datasets. All-21 denotes the average over the 21
development datasets.

\paragraph{Protocol.}
\label{sec:protocol}
Every learned component is evaluated \emph{leave-one-dataset-out}: the fuser that scores dataset $t$ is trained on the
other 20 datasets. This measures transfer to an unseen legal collection, which is what a deployed system faces. Fuser
configurations (feature sets, evidence types, gate inputs, numbers of experts and embedding models) were compared by
their leave-one-dataset-out All-21 average, so all 21 datasets informed configuration choices. Before any learned fuser
was run on the new datasets, two systems were frozen by a rule written in advance: the best All-21 configuration of each
family, with differences below 0.05 broken in favour of fewer reranker calls and embedding models, then of QPP gating.
Hypotheses, baselines and the selection rule were recorded in timestamped protocol files before the evaluation. The
linear fuser was the declared primary system, and the mixture of experts was added as a secondary system by a written
amendment before the evaluation run. Both were retrained on all 21 datasets and evaluated once on the three new datasets
against two declared baselines, short-evidence reranking and voyage-4-large with document--passage fusion. Untrained
baseline scores on Housing QA were inspected once before freezing, so we also report the average over the two datasets
never inspected, Legal RAG QA and Zalo (\cref{app:protocol}).

\paragraph{Baselines.} We compare with (i)~the strongest published single embedding models on MLEB, voyage-4-large and
Kanon 2 Embedder \citep{isaacus2025kanon2}, taken from the MLEB results file; (ii)~voyage-4-large with
document--passage fusion; (iii)~the two-model first stage; and (iv)~the first stage reranked by rerank-3 with short, medium or long evidence, ordered by the reranker score. Short-evidence reranking is the declared reranking baseline. Published reranking pipelines are not evaluated on these collections under a common protocol, so our
reranking baselines share the first stage and the reranker with our system and differ only in evidence and fusion.

\paragraph{Statistics.} We compare systems on each dataset with a two-sided paired sign-flip randomisation test
(10,000 permutations) on per-query \ndcg{} \citep{smucker2007comparison}, with Holm correction across datasets
\citep{holm1979simple}. Differences of macro averages use a stratified sign-flip test that flips per-query differences
within each dataset (5,000 permutations for All-21, so $p=0.0002$ is the smallest attainable value; 20,000 for the new
datasets). Confidence intervals for macro averages come from 2,000 bootstrap resamples of queries within each dataset
(\cref{tab:ci}). Differences are computed before rounding.

\paragraph{Implementation.} Embedding and reranking models are used through their providers' APIs: voyage-4-large
(1,024 dimensions), rerank-3 and, for the reranker comparison, rerank-2.5 \citep{voyage2025rerank25} from Voyage AI, and
pplx-embed-v1-4b (2,560 dimensions, int8) from Perplexity. Passages are measured in tokens of the pplx-embed tokenizer,
and whole documents are embedded up to about 30k tokens. Search is exact over normalised vectors and the fuser runs in
NumPy. A standalone implementation of the frozen system reproduces the offline rankings exactly (identical top-10 for all
queries of three datasets). All API calls were made in October 2026.

\section{Results}
\label{sec:results}
We organise the results around six questions: how much long evidence helps and where (RQ1), which of its parts and how
much of it matter (RQ2), what learned fusion adds (RQ3), how the system compares with published embedding models (RQ4),
whether it transfers to new datasets (RQ5) and what it costs (RQ6).

\begin{table}[t]
  \centering\small
  \caption{\textbf{Long evidence improves reranking without training, and learned fusion adds a smaller gain.} \ndcg{}
  macro-averaged over dataset groups. Learned fusers are evaluated leave-one-dataset-out; no other row involves training.
  MLEB-12 adds Legal RAG Bench and ECHR to MLEB-10. Evidence (\cref{sec:evidence}): short, the 1,200-character opening
  and the best passage; medium, up to 2,400 characters; long, up to 16,000 characters. CI: 95\% bootstrap interval of the All-21 average. Bold: best per column.}
  \label{tab:main}
  \setlength{\tabcolsep}{4.2pt}
  \begin{tabular}{@{}lcccccc@{\hspace{10pt}}c@{}}
\toprule
System & DEV-7 & MLEB-10 & MLEB-12 & BSARD & OALQA & All-21 & 95\% CI \\
\midrule
\multicolumn{8}{@{}l}{\textit{Published single embedding models (MLEB results file)}} \\
\quad voyage-4-large & -- & 86.38 & 81.05 & -- & -- & -- & -- \\
\quad Kanon 2 Embedder & -- & 86.03 & 81.86 & -- & -- & -- & -- \\
\midrule
\multicolumn{8}{@{}l}{\textit{Dense first stage (no training)}} \\
\quad voyage-4-large, doc + passage & 71.40 & 86.98 & 82.81 & 34.94 & 92.67 & 77.20 & 76.0--78.2 \\
\quad Two models, doc + passage & 73.40 & 86.74 & 82.29 & 36.05 & 92.09 & 77.59 & 76.5--78.7 \\
\midrule
\multicolumn{8}{@{}l}{\textit{First stage + rerank-3, ordered by the reranker (no training)}} \\
\quad Short evidence & 75.06 & 87.68 & 83.94 & 38.29 & 96.30 & 79.40 & 78.3--80.4 \\
\quad Medium evidence & 75.44 & 88.30 & 85.75 & 39.53 & \textbf{96.55} & 80.62 & 79.6--81.6 \\
\quad Long evidence & 75.60 & 88.87 & 86.81 & \textbf{39.75} & \textbf{96.55} & 81.30 & 80.3--82.3 \\
\midrule
\multicolumn{8}{@{}l}{\textit{Long evidence + learned fusion (leave-one-dataset-out)}} \\
\quad Linear fuser (5 models) & 75.56 & \textbf{89.32} & 87.07 & 38.14 & 96.37 & 81.34 & 80.3--82.3 \\
\quad MoE fuser (2 models) & \textbf{75.90} & 89.26 & \textbf{87.18} & 39.73 & 96.53 & \textbf{81.60} & 80.6--82.6 \\
\bottomrule
\end{tabular}
\end{table}

\begin{figure}[t]
  \centering
  \includegraphics{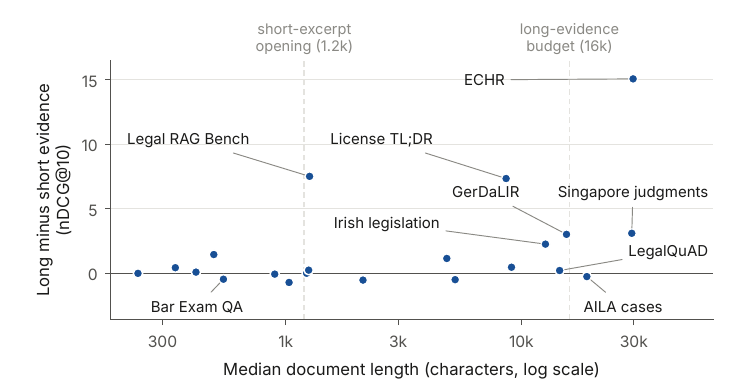}
  \caption{\textbf{The large gains occur on long documents, but length alone is a moderate predictor.} Gain of long over short evidence
  (fixed pipelines) against median document length, one point per dataset; Spearman $\rho=0.42$ ($p=0.06$).}
  \label{fig:gain}
\end{figure}

\subsection{RQ1: How much does long evidence help, and where?}
\label{sec:rq1}
Reading more of each candidate pays off without any training (\cref{tab:main}). Reranking the same 30 candidates with
short, medium and long evidence gives 79.40, 80.62 and 81.30 macro \ndcg{} over the 21 datasets, and each step is
significant (stratified $p=0.0002$ for medium vs.\ short, long vs.\ short and long vs.\ medium). On MLEB-12 long evidence
gains 2.87 points over short evidence (83.94 to 86.81). Long evidence is ahead of short evidence on 14 of the 21 datasets
and behind on six.

\Cref{fig:gain} shows where the gain comes from. The large gains are on collections of long documents, ECHR +15.1,
License TL;DR +7.3, Singapore judgments +3.1, GerDaLIR +3.0 and Irish legislation +2.3, and on Legal RAG Bench (+7.5).
Five of these are significant after Holm correction; License TL;DR has only 65 queries ($\pholm=0.28$). Legal RAG Bench
gains although its median document has only 1,262 characters. Many of its documents are longer than the short
excerpt, and for 17\% of its candidates the short excerpt omits the opening. Length alone predicts the gain only moderately
(Spearman $\rho=0.42$, $p=0.06$). LegalQuAD (+0.2) and Australian tax guidance ($-0.5$) have long documents but gain
nothing, UK legislation is at its ceiling (98.6 with short evidence), and AILA case documents, whose queries are
3,000-character fact descriptions, do not benefit from reranking with any evidence. On short documents, long and short evidence coincide. The one significant loss is on corporate lobbying ($-0.7$, $\pholm=0.03$). Per-dataset values are in \cref{tab:evidence}.

\begin{table}[t]
  \centering\small
  \caption{\textbf{The gain from long evidence holds for a second reranker.} \ndcg{} of the first stage
  reranked with short or long evidence by two cross-encoders (32K-token windows). $^{*}$\,$p<0.05$, paired sign-flip test.}
  \label{tab:rerankers}
  \setlength{\tabcolsep}{5pt}
  \begin{tabular}{@{}lrrrrrr@{}}
\toprule
 & \multicolumn{3}{c}{rerank-2.5} & \multicolumn{3}{c}{rerank-3} \\
\cmidrule(lr){2-4}\cmidrule(l){5-7}
Dataset & short & long & $\Delta$ & short & long & $\Delta$ \\
\midrule
ECHR & 52.91 & 69.67 & +16.76$^{*}$ & 55.79 & 70.86 & +15.07$^{*}$ \\
License TL;DR & 72.77 & 82.22 & +9.45$^{*}$ & 75.23 & 82.58 & +7.35$^{*}$ \\
Legal RAG Bench & 72.88 & 77.40 & +4.51$^{*}$ & 74.69 & 82.21 & +7.52$^{*}$ \\
GerDaLIR & 74.36 & 77.25 & +2.89$^{*}$ & 75.37 & 78.39 & +3.02$^{*}$ \\
\midrule
Average & 68.23 & 76.63 & +8.40 & 70.27 & 78.51 & +8.24 \\
\bottomrule
\end{tabular}
\end{table}

\paragraph{A second reranker.} With rerank-2.5 (\cref{tab:rerankers}), long evidence gains 16.76 points on ECHR, 9.45 on License TL;DR, 4.51 on Legal RAG Bench and 2.89 on GerDaLIR, all
significant, and 8.40 on average, against 8.24 with rerank-3. With either evidence rerank-3 is the stronger
model, yet rerank-2.5 with long evidence beats rerank-3 with short evidence on every dataset.

\subsection{RQ2: Which parts and how much of the evidence matter?}
\label{sec:rq2}

\begin{table}[t]
  \centering\small
  \caption{\textbf{Removing the query-matched passages costs most; the operative-part locator and the passage order make no measurable difference, and gains
  saturate at 16k characters.} \ndcg{} of fixed reranking pipelines. Long evidence
  spends 30\% of its budget on the opening, up to 45\% on query-matched passages and 25\% on the operative part; budget
  variants keep these shares. In parentheses: difference from long evidence; $^{*}$\,$p<0.05$ (paired sign-flip test,
  uncorrected). Variants change only documents longer than their budget. Bold: long evidence, the reference. ``= long'':
  License TL;DR has no located operative part; n/r: not run.}
  \label{tab:ablation}
  \setlength{\tabcolsep}{3.6pt}
  \begin{tabular}{@{}lr@{\,}lr@{\,}lr@{\,}lr@{\,}l@{}}
\toprule
Evidence & \multicolumn{2}{c}{ECHR} & \multicolumn{2}{c}{License TL;DR} & \multicolumn{2}{c}{GerDaLIR} & \multicolumn{2}{c}{LeCaRDv2} \\
\midrule
Short (1.2k opening + best passage) & 55.79 & {\scriptsize($-$15.07$^{*}$)} & 75.23 & {\scriptsize($-$7.35$^{*}$)} & 75.37 & {\scriptsize($-$3.02$^{*}$)} & 76.86 & {\scriptsize($-$1.15$^{*}$)} \\
Medium (800 + 2 passages + 800) & 63.45 & {\scriptsize($-$7.41$^{*}$)} & 79.44 & {\scriptsize($-$3.15)} & 77.66 & {\scriptsize($-$0.74)} & 77.75 & {\scriptsize($-$0.27)} \\
Long (16k) & \textbf{70.86} &  & \textbf{82.58} &  & \textbf{78.39} &  & \textbf{78.02} &  \\
\addlinespace[3pt]
\multicolumn{9}{@{}l}{\textit{Components (16k budget)}} \\
\quad closing text instead of located operative part & 70.39 & {\scriptsize($-$0.47)} & \multicolumn{2}{c}{\textcolor{black!45}{= long}} & 78.63 & {\scriptsize(+0.24)} & 77.97 & {\scriptsize($-$0.05)} \\
\quad no opening (passages take 75\%) & 69.59 & {\scriptsize($-$1.27)} & 83.01 & {\scriptsize(+0.42)} & \multicolumn{2}{c}{\textcolor{black!45}{n/r}} & \multicolumn{2}{c}{\textcolor{black!45}{n/r}} \\
\quad no query-matched passages (opening takes 75\%) & 64.87 & {\scriptsize($-$5.99$^{*}$)} & 80.97 & {\scriptsize($-$1.62)} & \multicolumn{2}{c}{\textcolor{black!45}{n/r}} & \multicolumn{2}{c}{\textcolor{black!45}{n/r}} \\
\quad passages in similarity order, not document order & 71.13 & {\scriptsize(+0.27)} & 82.17 & {\scriptsize($-$0.42)} & \multicolumn{2}{c}{\textcolor{black!45}{n/r}} & \multicolumn{2}{c}{\textcolor{black!45}{n/r}} \\
\addlinespace[3pt]
\multicolumn{9}{@{}l}{\textit{Budget}} \\
\quad 4k characters & 64.25 & {\scriptsize($-$6.61$^{*}$)} & 76.79 & {\scriptsize($-$5.80$^{*}$)} & \multicolumn{2}{c}{\textcolor{black!45}{n/r}} & \multicolumn{2}{c}{\textcolor{black!45}{n/r}} \\
\quad 8k characters & 69.60 & {\scriptsize($-$1.26)} & 79.77 & {\scriptsize($-$2.82)} & \multicolumn{2}{c}{\textcolor{black!45}{n/r}} & \multicolumn{2}{c}{\textcolor{black!45}{n/r}} \\
\quad 32k characters & 70.73 & {\scriptsize($-$0.13)} & 82.17 & {\scriptsize($-$0.42)} & \multicolumn{2}{c}{\textcolor{black!45}{n/r}} & \multicolumn{2}{c}{\textcolor{black!45}{n/r}} \\
\bottomrule
\end{tabular}
\end{table}

We change one aspect of long evidence at a time (\cref{tab:ablation}): all variants on ECHR and License TL;DR, and the
locator variant also on GerDaLIR and LeCaRDv2, the other datasets with many located operative parts.

\paragraph{Query-matched passages.} Removing them costs most. The excerpt then spends 75\% of the budget on the opening
and loses 5.99 points on ECHR ($p=0.0006$); on License TL;DR, with 65 queries, the loss of 1.62 is not significant. Even
without them, 16k characters of opening and operative part score 64.87 on ECHR, 9.1 points above short evidence, so
reading more of the judgment helps by itself and the query-matched passages are the most valuable use of the budget.
\paragraph{Passage order.} Keeping the selected passages in order of similarity instead of document order changes ECHR by $+$0.27 ($p=0.61$) and License TL;DR by $-$0.42 ($p=0.75$), so the reranker is not sensitive to the order of the passages.

\paragraph{Opening and operative part.} Removing the opening changes ECHR by $-1.27$ and License TL;DR by $+0.42$,
neither significant. Replacing the located operative part with the closing text changes ECHR by $-0.47$, GerDaLIR by
$+0.24$ and LeCaRDv2 by $-0.05$ (all $p>0.2$). Two facts explain why the locator adds little (\cref{tab:locator}).
First, the located text often lies in a part that long evidence contains anyway: in 74\% of the ECHR judgments longer
than the budget the operative part starts inside the closing window, and every located \emph{Tenor} in GerDaLIR lies
inside the opening. Second, an operative part that matches the query tends to be selected as a query-matched passage. In
the judgment of \cref{fig:teaser}, one selected passage already contains the beginning of the operative part, and the
excerpt without the locator still ranks the judgment first. The located part lies outside both the opening and the
closing window for 26\% of long ECHR judgments, in which further text follows the operative part (separate opinions in
33 of these 37), and for 70\% of long LeCaRDv2 judgments. There the locator adds text the excerpt would otherwise miss,
but the averages do not move. The frozen system keeps the locator because it was frozen before this ablation.

\begin{figure}[t]
  \centering
  \includegraphics{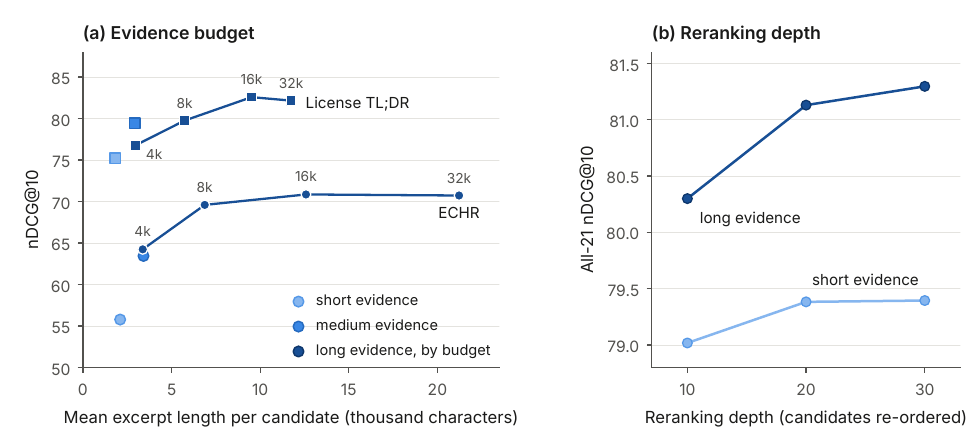}
  \caption{\textbf{Reading more pays off up to a 16k-character budget, and long evidence makes deeper reranking
  worthwhile.} (a)~\ndcg{} against the mean excerpt length per candidate for the 4k, 8k, 16k and 32k budgets of long
  evidence, with short and medium evidence for reference. (b)~All-21 \ndcg{} when the reranker re-orders only the first
  10, 20 or 30 candidates of the first stage.}
  \label{fig:howmuch}
\end{figure}

\paragraph{Budget.} Quality rises with the budget and saturates at 16k characters (\cref{fig:howmuch}a). On ECHR, budgets
of 4k, 8k, 16k and 32k characters give 64.25, 69.60, 70.86 and 70.73 \ndcg{}; doubling the budget to 32k raises the mean excerpt from 12.6k to 21.2k characters and leaves the score unchanged
($-0.13$, $p=0.90$). On License TL;DR the four budgets give 76.79, 79.77, 82.58 and 82.17. Only 17 of the 65 licences are longer than 16k characters, so the 32k budget lengthens the mean excerpt only from 9.5k to 11.7k characters, and the score does not change significantly ($-$0.42, $p=1.0$). At equal length the long-evidence construction has no advantage. With about 3k characters per candidate, the 4k excerpt
scores 64.25 on ECHR and 76.79 on License TL;DR, and medium evidence 63.45 and 79.44. The gain comes from reading more
of each document, and selecting what to read keeps the excerpt within a bounded budget.

\paragraph{Depth.} Long evidence also makes deeper reranking worthwhile (\cref{fig:howmuch}b). With short evidence,
re-ordering the first 10, 20 or 30 candidates gives 79.02, 79.38 and 79.40 on All-21, with long evidence 80.30, 81.13
and 81.30. The effect is largest on ECHR, where long evidence gains 7.7 points from 10 to 30 candidates (63.12 to
70.86) and short evidence 1.7 (54.05 to 55.79). A reranker that reads more can recognise relevant documents that the
first stage ranks low.

\subsection{RQ3: What does query-adaptive fusion add?}
\label{sec:rq3}

\begin{table}[t]
  \centering\small
  \caption{\textbf{Fusion design (leave-one-dataset-out \ndcg{}).} QPP: gate or interactions on query-performance
  signals. Corpus-descriptor gate: query length and corpus size only. $^{\dagger}$\,frozen primary system;
  $^{\ddagger}$\,frozen secondary system.}
  \label{tab:fuser}
  \begin{tabular}{@{}lccc@{}}
\toprule
Fuser configuration & All-21 & MLEB-10 & MLEB-12 \\
\midrule
Fixed long evidence (reranker order, no fuser) & 81.30 & 88.87 & 86.81 \\
\addlinespace[2pt]
Linear, 5 models, long evidence & 81.15 & 89.09 & 86.80 \\
Linear, 5 models, long evidence, + QPP interactions$^{\dagger}$ & 81.34 & 89.32 & 87.07 \\
Linear, 5 models, medium + long evidence, + QPP interactions & 81.36 & 89.11 & 86.97 \\
\addlinespace[2pt]
MoE, QPP gate, 5 models, long evidence & 81.55 & 89.28 & 87.14 \\
MoE, QPP gate, 2 models, long evidence$^{\ddagger}$ & 81.60 & 89.26 & 87.18 \\
MoE, corpus-descriptor gate, 2 models, long evidence & 81.59 & 89.21 & 87.12 \\
MoE, QPP gate, 5 models, medium + long evidence & 81.45 & 89.09 & 87.01 \\
\addlinespace[2pt]
MoE, QPP gate, 5 models, medium evidence & 81.26 & 89.02 & 86.60 \\
MoE, corpus-descriptor gate, 5 models, medium evidence & 81.33 & 89.21 & 86.75 \\
MoE, QPP gate, 3 experts, medium evidence & 81.26 & 89.02 & 86.60 \\
MoE, QPP gate, 5 models, short + medium evidence & 81.18 & 89.02 & 86.31 \\
\bottomrule
\end{tabular}
\end{table}

Learned fusion adds a smaller gain on top of long evidence. The mixture of experts raises All-21 from 81.30 to 81.60
(+0.31, stratified $p=0.03$). It is ahead on 10 of the 21 datasets and behind on 10, with the largest gain on Bar Exam QA
(+3.45) and the only Holm-significant one on legal summarisation (+0.84). The linear fuser adds +0.05 on All-21 but is
the best system on MLEB-10 (89.32).

\Cref{tab:fuser} isolates the design choices. (i)~Long evidence helps every fuser: the best fuser on medium evidence
(81.33, corpus-descriptor gate) only matches long evidence without any fuser (81.30). (ii)~With long evidence two
embedding models suffice; the mixture with five models scores 81.55. (iii)~A second reranker call with medium evidence
does not help (81.45 for the mixture, 81.36 for the linear fuser). (iv)~A QPP gate and a gate on corpus descriptors
perform alike (81.60 and 81.59), and the QPP gate needs only the query and its candidates, not statistics of the
collection. (v)~A third expert changes nothing (81.26 with and without it, medium evidence). Compared directly, the
mixture is ahead of the linear fuser on All-21 (+0.26, $p=0.03$) but not on MLEB-10, and it is significantly behind on
Bar Exam QA (67.4 vs.\ 70.4).

\subsection{RQ4: Comparison with published embedding models}
\label{sec:rq4}

\begin{figure}[t]
  \centering
  \includegraphics{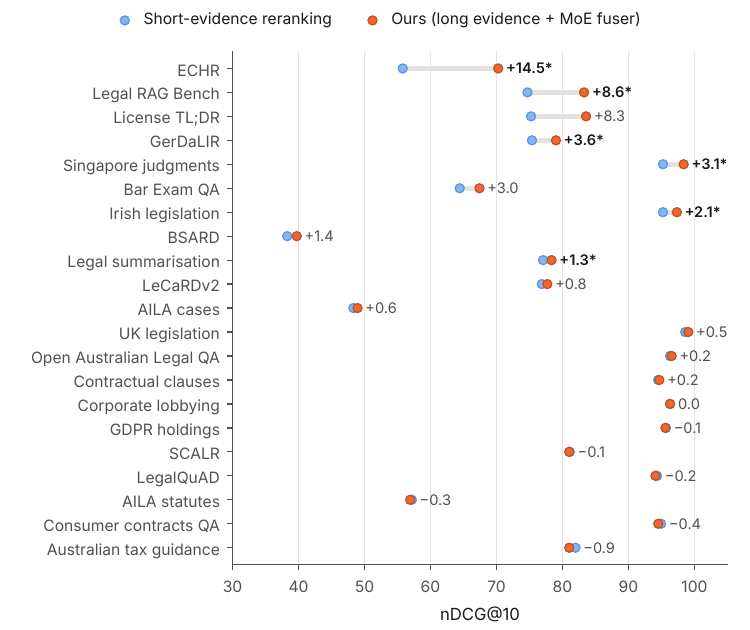}
  \caption{\textbf{Per-dataset effect of the full system.} \ndcg{} of short-evidence reranking and of our
  system (long evidence and MoE fuser, leave-one-dataset-out). $^{*}$ and bold: Holm-significant difference. No dataset
  is significantly worse.}
  \label{fig:perdataset}
\end{figure}

The full system scores 89.26 \ndcg{} on MLEB-10 and 87.18 on MLEB-12 with the mixture of experts, and 89.32 and 87.07
with the linear fuser (\cref{tab:main}). The best published single embedding models score 86.38 on MLEB-10
(voyage-4-large) and 81.86 on MLEB-12 (Kanon 2 Embedder). Our own measurement of single-vector voyage-4-large (86.32 and
80.89; \cref{tab:firststage}) agrees with its published scores (86.38 and 81.05) to within 0.2 points, so the numbers
are comparable.  Against short-evidence reranking, the system gains +2.21 on All-21 ($p=0.0002$). It is significantly better on six datasets after Holm correction and significantly worse on none
(\cref{fig:perdataset}; all systems per dataset in \cref{tab:perdataset}).

\subsection{RQ5: Does it transfer to new datasets?}
\label{sec:rq5}

\begin{table}[t]
  \centering\small
  \caption{\textbf{One-shot evaluation of the frozen systems on three new datasets.} Top: \ndcg{}; ``2 unseen'':
  average over Legal RAG QA and Zalo, never inspected before freezing. $^{\S}$\,descriptive rows, not part of the
  declared hypotheses. Bottom: margins and two-sided stratified sign-flip tests (20,000 permutations); Holm correction over the four declared hypotheses. $^{\P}$\,not part of the hypothesis family.}
  \label{tab:new}
  \setlength{\tabcolsep}{5pt}
  \begin{tabular}{@{}lccccc@{}}
\toprule
System & Housing QA & Legal RAG QA & Zalo & Macro (3) & Macro (2 unseen) \\
\midrule
voyage-4-large, doc + passage & 26.87 & 83.85 & 85.22 & 65.32 & 84.54 \\
Two-model first stage & 27.70 & 83.60 & 84.27 & 65.19 & 83.93 \\
\quad + rerank-3, short evidence & \textbf{29.58} & 81.15 & 86.22 & 65.65 & 83.68 \\
\quad + rerank-3, medium evidence$^{\S}$ & 28.51 & 81.63 & 88.49 & 66.21 & 85.06 \\
\quad + rerank-3, long evidence$^{\S}$ & 28.20 & 84.53 & 89.03 & 67.26 & 86.78 \\
\midrule
Long + linear fuser (primary) & 28.57 & \textbf{86.50} & 89.14 & 68.07 & 87.82 \\
Long + MoE fuser (secondary) & 28.93 & 86.27 & \textbf{89.47} & \textbf{68.22} & \textbf{87.87} \\
\bottomrule
\end{tabular}\\[6pt]
  \begin{tabular}{@{}llrcrc@{}}
\toprule
System & Compared with & $\Delta$ (3) & $p_{\text{Holm}}$ (3) & $\Delta$ (2 unseen) & $p$ (2 unseen) \\
\midrule
Linear (primary) & short-evidence reranking & +2.42 & 0.0002 & +4.13 & $<$0.0001 \\
Linear (primary) & voyage-4-large fusion & +2.76 & 0.0002 & +3.28 & $<$0.0001 \\
MoE (secondary) & short-evidence reranking & +2.57 & 0.0002 & +4.18 & $<$0.0001 \\
MoE (secondary) & voyage-4-large fusion & +2.91 & 0.0002 & +3.33 & $<$0.0001 \\
MoE (secondary) & linear (primary) & +0.15 & 0.60$^{\P}$ & +0.05 & 0.86 \\
\bottomrule
\end{tabular}
\end{table}

Both frozen systems beat both declared baselines on the three new datasets (\cref{tab:new}). They improve over
short-evidence reranking by +2.42 (linear) and +2.57 (mixture) and over voyage-4-large fusion by +2.76 and +2.91, each
with $\pholm=0.0002$. On the two datasets never inspected before freezing, the margins over short-evidence reranking grow
to +4.13 and +4.18. The gains are largest where the short excerpt loses the most text. Legal RAG QA, with a median
document of 12,351 characters, rises from 81.1 to 86.5 (linear), and Zalo, where the short excerpt omits the opening of
22\% of candidates, from 86.2 to 89.5 (mixture). Housing QA, which asks for the statute that answers a housing-law
question, is hard for every system (26.9 to 29.6), and both frozen systems are slightly below short-evidence reranking
there (28.6 and 28.9 vs.\ 29.6). The two frozen systems do not differ significantly (+0.15, $p=0.60$). The descriptive
rows repeat the ordering seen on the development datasets: long evidence alone (67.26) beats medium (66.21) and short
(65.65) evidence, and fusion adds about one more point.

\subsection{RQ6: What does it cost?}
\label{sec:rq6}

\begin{table}[t]
  \centering\small
  \caption{\textbf{Live latency of the MoE system} in milliseconds (p50 per stage; 15 queries per corpus; two
  query embeddings in parallel, one reranker call). The ECHR run was paced to respect the reranker's token rate limit.}
  \label{tab:latency}
  \begin{tabular}{@{}lrrrrrr@{}}
\toprule
Corpus & Embed & Search + features & Rerank & Fuser & Total p50 & Total p95 \\
\midrule
Legal RAG Bench (4,876 docs) & 131 & 26 & 142 & 0.2 & \textbf{302} & 334 \\
ECHR (200 judgments, paced) & 141 & 31 & 294 & 0.2 & \textbf{489} & 573 \\
\bottomrule
\end{tabular}
\end{table}

The mixture-of-experts system needs two query embeddings, requested in parallel, and one reranker call. Measured live
with warm connections, it answers in 302\,ms (p50; p95 334\,ms) on Legal RAG Bench with 4,876 documents and in 489\,ms
(p95 573\,ms) on 200 long ECHR judgments (\cref{tab:latency}). Exact search and feature computation take 26--31\,ms and
the fuser 0.2\,ms, so the reranker call dominates for long documents. Building the excerpts needs no model call, since the passage
similarities come from the first stage, and the price of long evidence is paid in reranker tokens. On collections of long judgments it uses about 99k (Singapore judgments) to 110k (GerDaLIR) tokens per query, as
reported by the API for the logged runs (389 and 59 queries), against 19k per query for medium evidence averaged over
all 6,464 queries of the 21 datasets.  The budget sweep shows that 16k characters is enough, and on documents shorter than 2,400 characters long and medium
evidence are the same excerpt.

\section{Analysis}
\label{sec:analysis}

\begin{figure}[t]
  \centering
  \includegraphics{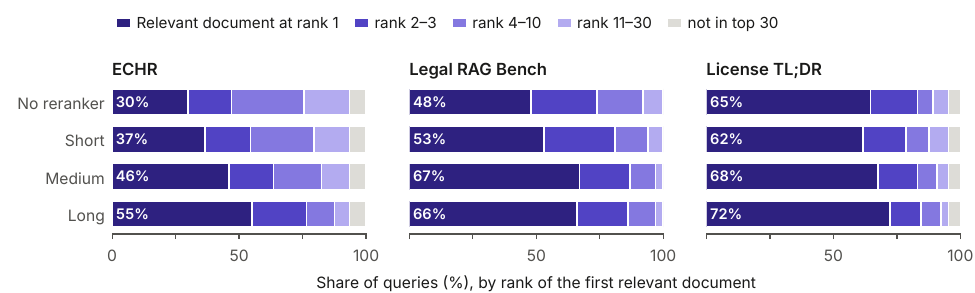}
  \caption{\textbf{Long evidence moves relevant documents from ranks 4--30 to rank 1.} Rank of the first relevant
  document after reranking with each evidence type (fixed pipelines). The light grey segment is the first stage's recall
  ceiling: relevant documents outside the 30 candidates.}
  \label{fig:rank}
\end{figure}

\subsection{Where the relevant document moves}
\Cref{fig:rank} follows the first relevant document. On ECHR, long evidence raises the share of queries with the
relevant judgment at rank~1 from 30\% (first stage) and 36.5\% (short evidence) to 55\%, and MRR@10 from 0.42 and 0.48
to 0.66. The gain comes from the middle of the list. The share at ranks 4--10 falls from 25\% to 11\% and at ranks
11--30 from 14\% to 6\%. The 6.5\% of ECHR queries whose judgment is not among the 30 candidates cannot be helped by any
evidence. On License TL;DR, short-evidence reranking is worse than no reranking (61.5\% vs.\ 64.6\% at rank~1), medium
evidence edges past the first stage (67.7\%) and long evidence clearly (72.3\%). The judgment in \cref{fig:teaser}
follows the same pattern. Short evidence pushes a correctly retrieved judgment from rank~1 to rank~12 and long evidence
restores it. Without the query-matched passages, or with half the budget, it ends at rank~3, and without the opening or
the locator it stays at rank~1.

\subsection{What the gate learns}
\label{sec:gate}

\begin{figure}[t]
  \centering
  \includegraphics{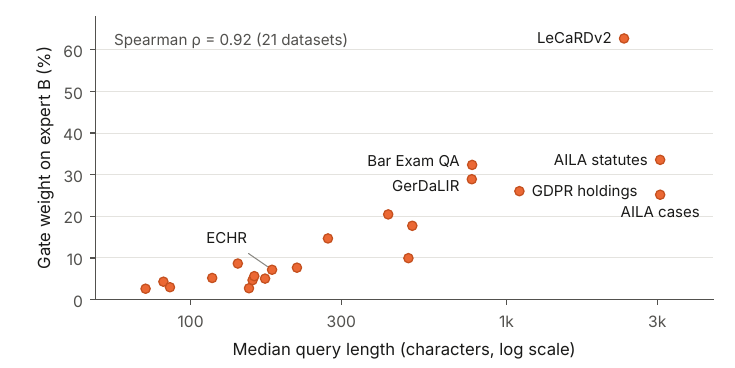}
  \caption{\textbf{The learned gate acts mostly as a query-length switch.} Average gate weight on expert B, which discounts the reranker, for each held-out dataset (leave-one-dataset-out models) against the dataset's median
  query length.}
  \label{fig:gate}
\end{figure}

The two experts of the final mixture (\cref{tab:weights}) take different stances. Expert A trusts the reranker. Per
standard deviation, it weights the raw reranker score by +1.14, the log reranker rank by $-0.66$ and the reranker
$z$-score by +0.36, together with voyage-4-large passage (+0.50) and document (+0.34) similarity. Expert B has small
weights (total absolute weight 1.2 against 3.5) and gives the reranker almost no weight (+0.08 raw score, $-0.10$
$z$-score, +0.11 log rank). The gate moves weight to B for long queries (+0.95 per standard deviation of log query
length), for small reranker margins ($-0.38$) and low reranker top scores ($-0.21$), and when the first stage is
confident (+0.21). Otherwise A dominates (bias $-2.66$).

Across held-out datasets the gate behaves mostly as a switch on query length (\cref{fig:gate}). The average weight on
expert B rises with the median query length (Spearman $\rho=0.92$), from 3\% on LegalQuAD to 34\%
on AILA statutes and 63\% on LeCaRDv2, whose queries are full case descriptions. It does not follow how much the reranker
helps on a dataset ($\rho=-0.20$, $p=0.39$). The two datasets on which reranking hurts most, Bar Exam QA ($-3.7$ against
the first stage) and AILA case documents ($-1.0$), both have long fact-pattern queries, and the gate uses query length as a proxy for this rather than estimating reranker quality directly. The proxy pays off on Bar Exam QA (+3.45
over long evidence) and costs little elsewhere. The largest losses against long evidence are $-0.60$ on ECHR and
$-0.46$ on LegalQuAD, neither significant.

\subsection{First-stage design}
Document--passage fusion with per-query robust calibration improves every embedding model we tested, by +0.20 to +1.96
\ndcg{} on MLEB-10 and +1.06 to +2.06 on MLEB-12 (\cref{tab:firststage}); voyage-4-large gains +0.66 and +1.92. On
DEV-7, 256-token passages that respect paragraph and sentence boundaries outperform 512- and 1,024-token passages,
50\%-overlap windows and the semchunk splitter\footnote{\url{https://pypi.org/project/semchunk/}} (\cref{tab:chunking}).
The first stage also bounds what reranking can reach. Recall@30 is at least 0.95 on 14 of the 21 datasets, but 0.61 on
BSARD, 0.67 on LeCaRDv2 and 0.78 on AILA case documents (\cref{tab:evidence}).

\subsection{Remaining failure modes}
Three kinds of query remain hard. \emph{Statute questions in lay language}: on BSARD only 61\% of relevant articles reach
the 30 candidates, and on Housing QA no system exceeds 30 \ndcg{}, so candidate generation is the bottleneck.
\emph{Reasoning-heavy fact patterns}: on Bar Exam QA reranking stays below the first stage with every evidence type
(about 64 vs.\ 67.7). The mixture of experts recovers most of the gap (67.4), and the linear fuser surpasses the first
stage (70.4). \emph{Long queries against long documents}: on AILA case documents (3k-character queries,
19k-character judgments), reranking stays below the first stage (48.1--48.3 vs.~49.0).

\section{Limitations}
\label{sec:limitations}
Our system is a pipeline, and the only published systems we compare with are single embedding models. All 21
development datasets informed configuration choices. The one-shot test guards against selection effects but covers
three datasets, and baseline scores on one of them were seen before freezing. The component and budget ablations cover ECHR and License TL;DR, the locator ablation two further datasets, and the
reranker comparison two models from one provider on four datasets. Long evidence
multiplies reranker token use on collections of long documents, which matters under per-minute rate limits. The
operative-part markers cover the legal traditions in our data, and other jurisdictions would need their own, although
the ablations suggest that the closing text is an adequate substitute. The system relies on commercial models
(voyage-4-large, pplx-embed-v1-4b, rerank-3), so exact numbers depend on model versions.

\section{Conclusion}
\label{sec:conclusion}
This paper addresses reranking for long legal documents by deciding what the reranker reads. The key idea, long
query-focused evidence, spends the reranker's window on the passages most similar to the query, kept in order within a
16k-character excerpt, which lets an off-the-shelf reranker judge text far from the opening of a document. Without
training it lifts reranking most on long judgments, licences and legislation, by up to 15 points on ECHR, and it does so for two different rerankers. A small query-adaptive fuser trained across datasets adds a smaller gain by discounting the reranker for long
fact-pattern queries. Together they exceed the best published embedding models on MLEB, transfer to new legal datasets
in a one-shot test and answer a query in under half a second at the median. The main limitation lies upstream of the
reranker: for statute questions asked in lay language many relevant articles (39\% on BSARD) never reach it, and
candidate generation for such queries is the next step.

\renewcommand{\bibfont}{\small}
\setlength{\bibsep}{1pt plus 1pt}
\bibliographystyle{plainnat}
\bibliography{references}

\clearpage
\raggedbottom
\appendix
\renewcommand{\thetable}{A\arabic{table}}
\setcounter{table}{0}

\section{Datasets}
\label{app:datasets}
\Cref{tab:datasets} lists the 24 datasets. DEV-7 and BSARD come from the MTEB legal suite \citep{muennighoff2023mteb};
MLEB-12, OALQA, Housing QA and Legal RAG QA from the Isaacus releases on Hugging Face; Zalo from its Hugging Face
release (test split). ECHR queries state the outcome of a case (for example ``Violation of Art.~6-1; Pecuniary damage
-- claim dismissed''), and the relevant document is the judgment. Legal RAG QA is built from an open criminal-law
textbook; we found no shared text between its corpus and that of Legal RAG Bench.

\begin{table}[H]
  \centering
  \caption{\textbf{Datasets.} Rel./q.: relevant documents per query. Query and document lengths are medians in
  characters.}
  \label{tab:datasets}
  \setlength{\tabcolsep}{4.5pt}
  \footnotesize
  \begin{tabular}{@{}llcrrrrr@{}}
\toprule
Dataset & Group & Lang. & Queries & Docs & Rel./q. & Query len. & Doc. len. \\
\midrule
AILA case documents & DEV-7 & en & 50 & 186 & 3.90 & 3,063 & 18,958 \\
AILA statutes & DEV-7 & en & 50 & 82 & 4.34 & 3,063 & 898 \\
Legal summarisation & DEV-7 & en & 284 & 438 & 1.55 & 82 & 340 \\
Corporate lobbying & DEV-7 & en & 340 & 319 & 1.00 & 157 & 1,033 \\
LegalQuAD & DEV-7 & de & 200 & 200 & 1.00 & 72 & 14,530 \\
LeCaRDv2 & DEV-7 & zh & 159 & 3,795 & 24.50 & 2,354 & 4,825 \\
GerDaLIR (small) & DEV-7 & de & 500 & 2,000 & 1.15 & 776 & 15,541 \\
\addlinespace[2pt]
Bar Exam QA & MLEB-10 & en & 117 & 116 & 1.00 & 778 & 544 \\
SCALR & MLEB-10 & en & 120 & 523 & 1.00 & 422 & 236 \\
Singapore judicial keywords & MLEB-10 & en & 500 & 500 & 1.00 & 489 & 29,403 \\
GDPR holdings & MLEB-10 & en & 500 & 500 & 1.00 & 1,098 & 1,226 \\
Australian tax guidance & MLEB-10 & en & 112 & 105 & 1.00 & 503 & 5,235 \\
Irish legislative summaries & MLEB-10 & en & 500 & 500 & 1.00 & 172 & 12,650 \\
UK legislative long titles & MLEB-10 & en & 78 & 78 & 1.00 & 153 & 9,079 \\
Contractual clauses & MLEB-10 & en & 45 & 90 & 2.00 & 117 & 416 \\
License TL;DR & MLEB-10 & en & 65 & 65 & 1.00 & 217 & 8,613 \\
Consumer contracts QA & MLEB-10 & en & 198 & 82 & 1.00 & 86 & 2,127 \\
\addlinespace[2pt]
Legal RAG Bench & MLEB-12 & en & 100 & 4,876 & 1.00 & 272 & 1,262 \\
ECHR & MLEB-12 & en & 200 & 200 & 1.00 & 181 & 29,790 \\
\addlinespace[2pt]
BSARD & other & fr & 222 & 22,633 & 1.00 & 141 & 495 \\
Open Australian Legal QA & other & en & 2,124 & 2,124 & 1.00 & 159 & 1,251 \\
\addlinespace[2pt]
Housing QA & New-3 & en & 107 & 340 & 4.67 & 106 & 592 \\
Legal RAG QA & New-3 & en & 138 & 190 & 1.58 & 437 & 12,351 \\
Zalo legal retrieval & New-3 & vi & 788 & 61,425 & 1.01 & 80 & 889 \\
\bottomrule
\end{tabular}
\end{table}

\section{Protocol record}
\label{app:protocol}
All times are UTC on the day of the evaluation.
\begin{itemize}
  \item 05:04. Protocol for the new datasets written before any result on them was computed: datasets, systems and two
  hypotheses (the primary linear fuser beats short-evidence reranking and voyage-4-large fusion on the macro average of
  the three datasets). Label-free embeddings and reranker scores could be computed before freezing; relevance labels
  were to be read only by the final evaluation.
  \item 07:13. Amendment, written before any learned fuser was run on the new datasets: the mixture of experts becomes a
  secondary system with the same two hypotheses, the selection rule of \cref{sec:protocol} is fixed, and the tests are
  specified (two-sided stratified sign-flip test, 20,000 permutations, Holm correction over the four hypotheses).
  \item 07:47--07:59. Housing QA was included by mistake in a command that compared evidence variants on a development
  dataset, so fixed pipelines (no learned fuser) were scored on it. The other two new datasets were not touched. The
  event was recorded, the selection rule was applied unchanged, and the average over the other two datasets was added to
  the report.
  \item 09:47. Both systems frozen by the rule; checksums of the code recorded.
  \item 09:54. Single complete evaluation run. An earlier run after freezing had stopped with an out-of-memory error
  before producing any output. The label-free features of the Vietnamese dataset were then built with a memory-bounded
  implementation that reproduces the frozen feature code bit for bit on four datasets, and the evaluation script
  verified all checksums before it ran.
\end{itemize}

\section{Per-dataset results}
\label{app:perdataset}
\Cref{tab:perdataset} gives \ndcg{} on every dataset for the first stage, the three fixed reranking pipelines and
both fusers, and \cref{tab:ci} gives bootstrap intervals for the group averages.
\begin{table}[H]
  \centering
  \caption{\textbf{Per-dataset \ndcg{}} (one decimal; group averages with two). Fusers are evaluated
  leave-one-dataset-out. $^{\dagger}$\,MoE significantly better than short-evidence reranking after Holm correction.
  Bold: best per row.}
  \label{tab:perdataset}
  \setlength{\tabcolsep}{4.5pt}
  \footnotesize
  \begin{tabular}{@{}lrrrrrrr@{}}
\toprule
 & \multicolumn{2}{c}{First stage} & \multicolumn{3}{c}{+ rerank-3, evidence} & \multicolumn{2}{c}{Long + fuser} \\
\cmidrule(lr){2-3}\cmidrule(lr){4-6}\cmidrule(l){7-8}
Dataset & voyage-4-large & two models & short & medium & long & linear & MoE \\
\midrule
AILA case documents & 47.8 & \textbf{49.0} & 48.3 & 48.3 & 48.1 & 48.8 & 48.9 \\
AILA statutes & 48.3 & 55.5 & 57.2 & \textbf{57.9} & 57.1 & 55.4 & 56.9 \\
Legal summarisation & 77.8 & 75.4 & 77.1 & 77.3 & 77.5 & \textbf{78.5} & 78.3$^{\dagger}$ \\
Corporate lobbying & \textbf{96.4} & 96.0 & 96.3 & 95.7 & 95.6 & 96.3 & 96.3 \\
LegalQuAD & 86.6 & 86.1 & 94.3 & 93.5 & \textbf{94.5} & 93.5 & 94.1 \\
LeCaRDv2 & 69.0 & 75.6 & 76.9 & 77.8 & \textbf{78.0} & 77.8 & 77.7 \\
GerDaLIR (small) & 73.9 & 76.0 & 75.4 & 77.7 & 78.4 & 78.5 & \textbf{79.0}$^{\dagger}$ \\
\addlinespace[2pt]
Bar Exam QA & 66.8 & 67.7 & 64.4 & 64.0 & 64.0 & \textbf{70.4} & 67.4 \\
SCALR & 78.4 & 78.7 & \textbf{81.1} & \textbf{81.1} & \textbf{81.1} & 80.6 & 81.0 \\
Singapore judicial keywords & 97.2 & 97.0 & 95.2 & 97.4 & 98.3 & \textbf{98.4} & \textbf{98.4}$^{\dagger}$ \\
GDPR holdings & 91.2 & 91.0 & \textbf{95.7} & \textbf{95.7} & \textbf{95.7} & 95.3 & 95.6 \\
Australian tax guidance & 79.5 & 81.1 & \textbf{82.0} & 80.5 & 81.5 & 80.4 & 81.0 \\
Irish legislative summaries & 93.2 & 93.6 & 95.2 & 96.3 & \textbf{97.5} & 97.1 & 97.3$^{\dagger}$ \\
UK legislative long titles & 97.0 & 97.5 & 98.6 & \textbf{99.5} & 99.1 & 98.9 & 99.1 \\
Contractual clauses & 92.5 & 91.1 & 94.5 & 94.6 & 94.6 & 94.4 & \textbf{94.7} \\
License TL;DR & 83.1 & 77.3 & 75.2 & 79.4 & 82.6 & 83.4 & \textbf{83.6} \\
Consumer contracts QA & 90.9 & 92.3 & \textbf{94.9} & 94.4 & 94.4 & 94.4 & 94.5 \\
\addlinespace[2pt]
Legal RAG Bench & 70.8 & 70.2 & 74.7 & 82.5 & 82.2 & 81.2 & \textbf{83.3}$^{\dagger}$ \\
ECHR & 53.1 & 49.9 & 55.8 & 63.5 & \textbf{70.9} & 70.4 & 70.3$^{\dagger}$ \\
BSARD & 34.9 & 36.1 & 38.3 & 39.5 & \textbf{39.7} & 38.1 & \textbf{39.7} \\
Open Australian Legal QA & 92.7 & 92.1 & 96.3 & \textbf{96.5} & \textbf{96.5} & 96.4 & \textbf{96.5} \\
\midrule
DEV-7 & 71.40 & 73.40 & 75.06 & 75.44 & 75.60 & 75.56 & \textbf{75.90} \\
MLEB-10 & 86.98 & 86.74 & 87.68 & 88.30 & 88.87 & \textbf{89.32} & 89.26 \\
MLEB-12 & 82.81 & 82.29 & 83.94 & 85.75 & 86.81 & 87.07 & \textbf{87.18} \\
All-21 & 77.20 & 77.59 & 79.40 & 80.62 & 81.30 & 81.34 & \textbf{81.60} \\
\bottomrule
\end{tabular}
\end{table}

\begin{table}[H]
  \centering
  \caption{\textbf{Macro \ndcg{} with 95\% bootstrap intervals} (2,000 resamples of queries within each dataset).}
  \label{tab:ci}
  \setlength{\tabcolsep}{4pt}
  \footnotesize
  \begin{tabular}{@{}lcccc@{}}
\toprule
System & DEV-7 & MLEB-10 & MLEB-12 & All-21 \\
\midrule
voyage-4-large, doc + passage & 71.40 [69.20, 73.40] & 86.98 [85.50, 88.44] & 82.81 [81.32, 84.20] & 77.20 [76.03, 78.25] \\
Two-model first stage & 73.40 [71.44, 75.29] & 86.74 [85.25, 88.23] & 82.29 [80.88, 83.73] & 77.59 [76.51, 78.67] \\
+ rerank-3, short & 75.06 [73.06, 76.99] & 87.68 [86.23, 89.14] & 83.94 [82.54, 85.30] & 79.40 [78.32, 80.40] \\
+ rerank-3, medium & 75.44 [73.44, 77.32] & 88.30 [86.88, 89.70] & 85.75 [84.39, 86.99] & 80.62 [79.60, 81.61] \\
+ rerank-3, long & 75.60 [73.64, 77.57] & 88.87 [87.52, 90.16] & 86.81 [85.50, 88.05] & 81.30 [80.27, 82.26] \\
Long + linear fuser & 75.56 [73.58, 77.46] & 89.32 [87.94, 90.65] & 87.07 [85.74, 88.29] & 81.34 [80.32, 82.32] \\
Long + MoE fuser & 75.90 [73.96, 77.80] & 89.26 [87.87, 90.56] & 87.18 [85.89, 88.36] & 81.60 [80.60, 82.55] \\
\bottomrule
\end{tabular}
\end{table}

\section{Evidence details}
\label{app:evidence}
\begin{table}[H]
  \centering
  \caption{\textbf{Evidence length per dataset} (fixed pipelines), sorted by median document length.
  $^{\dagger}$\,long vs.\ short significant after Holm correction. Short: no opening = share of candidates whose short
  excerpt does not start at the beginning of the document. Operative part found: share of documents with a located
  marker. Recall@30: first-stage recall of relevant documents among the 30 candidates.}
  \label{tab:evidence}
  \setlength{\tabcolsep}{4pt}
  \footnotesize
  \begin{tabular}{@{}lrrrrrrrr@{}}
\toprule
 & Median & \multicolumn{3}{c}{nDCG@10 by evidence} & Long $-$ & Short: no & Operative & Recall \\
\cmidrule(lr){3-5}
Dataset & doc. chars & short & medium & long & short & opening & part found & @30 \\
\midrule
SCALR & 236 & 81.1 & 81.1 & 81.1 & 0.0 & 0\% & 0\% & 97\% \\
Legal summarisation & 340 & 77.1 & 77.3 & 77.5 & +0.4 & 1\% & 0\% & 94\% \\
Contractual clauses & 416 & 94.5 & 94.6 & 94.6 & +0.1 & 1\% & 0\% & 99\% \\
BSARD & 495 & 38.3 & 39.5 & 39.7 & +1.5 & 14\% & 0\% & 61\% \\
Bar Exam QA & 544 & 64.4 & 64.0 & 64.0 & $-$0.5 & 10\% & 0\% & 97\% \\
AILA statutes & 898 & 57.2 & 57.9 & 57.1 & $-$0.1 & 6\% & 0\% & 91\% \\
Corporate lobbying & 1,033 & 96.3 & 95.7 & 95.6 & $-$0.7$^{\dagger}$ & 5\% & 0\% & 99\% \\
GDPR holdings & 1,226 & 95.7 & 95.7 & 95.7 & 0.0 & 13\% & $<$1\% & 99\% \\
Open Australian Legal QA & 1,251 & 96.3 & 96.5 & 96.5 & +0.2 & 8\% & 1\% & 98\% \\
Legal RAG Bench & 1,262 & 74.7 & 82.5 & 82.2 & +7.5$^{\dagger}$ & 17\% & 0\% & 100\% \\
Consumer contracts QA & 2,127 & 94.9 & 94.4 & 94.4 & $-$0.5 & 8\% & 0\% & 100\% \\
LeCaRDv2 & 4,825 & 76.9 & 77.8 & 78.0 & +1.2 & 6\% & 99\% & 67\% \\
Australian tax guidance & 5,235 & 82.0 & 80.5 & 81.5 & $-$0.5 & 6\% & 0\% & 99\% \\
License TL;DR & 8,613 & 75.2 & 79.4 & 82.6 & +7.3 & 4\% & 0\% & 95\% \\
UK legislative long titles & 9,079 & 98.6 & 99.5 & 99.1 & +0.5 & 3\% & 0\% & 100\% \\
Irish legislative summaries & 12,650 & 95.2 & 96.3 & 97.5 & +2.3$^{\dagger}$ & 6\% & 1\% & 100\% \\
LegalQuAD & 14,530 & 94.3 & 93.5 & 94.5 & +0.2 & 3\% & 1\% & 98\% \\
GerDaLIR (small) & 15,541 & 75.4 & 77.7 & 78.4 & +3.0$^{\dagger}$ & 5\% & 66\% & 88\% \\
AILA case documents & 18,958 & 48.3 & 48.3 & 48.1 & $-$0.3 & 6\% & 73\% & 78\% \\
Singapore judicial keywords & 29,403 & 95.2 & 97.4 & 98.3 & +3.1$^{\dagger}$ & 3\% & 20\% & 100\% \\
ECHR & 29,790 & 55.8 & 63.5 & 70.9 & +15.1$^{\dagger}$ & 1\% & 100\% & 94\% \\
\bottomrule
\end{tabular}
\end{table}

\begin{table}[H]
  \centering
  \caption{\textbf{Where the located operative part lies} in documents longer than the evidence budget. In opening:
  starts within the opening share; in closing: starts within the closing window (the last 25\% of the budget);
  elsewhere: outside both, so the locator adds text that the excerpt would otherwise miss.}
  \label{tab:locator}
  \small
  \begin{tabular}{@{}lrrrrrr@{}}
\toprule
Dataset & Documents & Over budget & Located & In opening & In closing & Elsewhere \\
\midrule
ECHR & 200 & 140 & 140 & 0 & 103 & 37 \\
LeCaRDv2 & 3,795 & 904 & 903 & 0 & 271 & 632 \\
GerDaLIR (small) & 2,000 & 974 & 687 & 687 & 0 & 0 \\
AILA case documents & 186 & 110 & 76 & 0 & 72 & 4 \\
Singapore judicial keywords & 500 & 382 & 81 & 0 & 73 & 8 \\
\bottomrule
\end{tabular}
\end{table}

\paragraph{Operative-part markers.}
\label{app:markers}
German judgments are checked first: a \emph{Tenor} heading within the first 3,000 characters, ending before
\emph{Gründe}, \emph{Tatbestand} or \emph{Entscheidungsgründe}. Otherwise the text after its first 30\% is searched for
the following markers in priority order, and the last occurrence of the first marker that matches is taken:
``FOR THESE REASONS, THE COURT''; ``FOR THESE REASONS''; ``THE COURT UNANIMOUSLY''; ``IT IS (HEREBY) ORDERED''; a line
reading ``ORDER'' or ``ORDERS''; a line reading ``DISPOSITION''; a line reading ``CONCLUSION'' or ``CONCLUSIONS''
(optionally numbered); \cjk{判决如下}; \cjk{裁定如下}; ``the appeal(s) is/are/stand(s) (accordingly/hereby)
allowed/dismissed/disposed of''; ``appeal(s) allowed/dismissed''. The headings and the bare ``FOR THESE REASONS'' are
matched case-sensitively, the other phrases case-insensitively. Up to 25\% of the budget is taken from the located
position.

\section{First-stage and fuser details}
\label{app:firststage}
\begin{table}[H]
  \centering
  \caption{\textbf{Document--passage fusion improves every embedding model} (\ndcg{}). Single vector: whole-document
  cosine only.}
  \label{tab:firststage}
  \small
  \begin{tabular}{@{}lcccc@{}}
\toprule
 & \multicolumn{2}{c}{MLEB-10} & \multicolumn{2}{c}{MLEB-12} \\
\cmidrule(lr){2-3}\cmidrule(l){4-5}
Embedding model & single vector & doc + passage & single vector & doc + passage \\
\midrule
pplx-embed-v1-0.6b & 77.24 & 78.41 & 69.89 & 71.20 \\
voyage-law-2 & 79.67 & 81.63 & 72.77 & 74.83 \\
pplx-embed-v1-4b & 81.77 & 82.63 & 75.56 & 76.62 \\
voyage-4-lite & 82.71 & 83.57 & 76.34 & 77.90 \\
voyage-4 & 85.35 & 85.55 & 79.71 & 80.87 \\
voyage-4-large & 86.32 & 86.98 & 80.89 & 82.81 \\
\bottomrule
\end{tabular}
\end{table}

\begin{table}[H]
  \centering
  \caption{\textbf{Passage segmentation on DEV-7} (voyage-4-lite, document--passage fusion; \ndcg{}).}
  \label{tab:chunking}
  \small
  \begin{tabular}{@{}lc@{}}
\toprule
Passage segmentation & DEV-7 nDCG@10 \\
\midrule
Boundary-respecting packing, 256 tokens & 69.01 \\
Boundary-respecting packing, 512 tokens & 68.64 \\
Boundary-respecting packing, 1,024 tokens & 67.61 \\
512-token windows, 50\% overlap & 68.71 \\
semchunk recursive splitter, 512 tokens & 68.49 \\
\bottomrule
\end{tabular}
\end{table}

\begin{table}[H]
  \centering
  \caption{\textbf{Weights of the final mixture of experts} (trained on all 21 datasets; standardised inputs). Left:
  expert weights on candidate features. Right: gate logit of expert B minus expert A.}
  \label{tab:weights}
  \setlength{\tabcolsep}{4pt}
  \small
  \begin{tabular}{@{}lrr@{\hspace{12pt}}lr@{}}
\toprule
Candidate feature & Expert A & Expert B & Gate input & B $-$ A \\
\midrule
whole-document $z$, voyage-4-large & +0.34 & $-$0.03 & first-stage top-1 score & +0.21 \\
whole-document $z$, pplx-embed-v1-4b & +0.06 & +0.16 & first-stage top-1 margin & $-$0.13 \\
best-passage $z$, voyage-4-large & +0.50 & $-$0.09 & reranker top-1 score & $-$0.21 \\
best-passage $z$, pplx-embed-v1-4b & $-$0.04 & +0.09 & reranker top-1 margin & $-$0.38 \\
second-best passage $z$ & +0.01 & $-$0.15 & agreement reranker / first stage & +0.12 \\
first-passage $z$ & $-$0.02 & $-$0.06 & agreement document / passage view & +0.15 \\
last-passage $z$ & +0.06 & +0.10 & agreement between the two models & $-$0.03 \\
log first-stage rank & $-$0.18 & $-$0.08 & top-10 coherence & +0.07 \\
log number of passages & $-$0.15 & $-$0.12 & log query length & +0.95 \\
reranker score (raw) & +1.14 & +0.08 & bias & $-$2.66 \\
reranker score ($z$ within the 30) & +0.36 & $-$0.10 &  &  \\
log reranker rank & $-$0.66 & +0.11 &  &  \\
\bottomrule
\end{tabular}
\end{table}

\paragraph{Hyper-parameters.}
\label{app:fuser}
Passages: at most 256 tokens. First stage: $K=30$; equal weights for the two views and the two models. Evidence:
$B=16{,}000$ characters (8,000 for Chinese and Japanese text), split 30/45/25\%. Mixture of experts: two experts,
$\lambda=0.01$ on $\mathbf W$ and $\mathbf V$, L-BFGS with strong Wolfe line search, at most 200 iterations. Linear
fuser: $\lambda=0.3$, L-BFGS-B, at most 800 iterations. Both fusers standardise features with training-set statistics
and give every training dataset equal weight.

\end{document}